\documentclass[10pt,conference]{IEEEtran}

\usepackage{amsmath,amssymb}
\usepackage{graphicx}
\usepackage{booktabs}
\usepackage{multirow}
\usepackage{array}
\usepackage{xcolor}
\usepackage{url}
\usepackage{cite}
\usepackage[colorlinks=true, citecolor=blue!55!black, linkcolor=blue!55!black, urlcolor=blue!55!black]{hyperref}
\usepackage[caption=false,font=footnotesize]{subfig}
\usepackage{placeins}
\usepackage{float}
\usepackage{dblfloatfix}
\usepackage{cuted}

\begin{document}

\title{SIGMA: Self-supervised Isotropic-Gaussian-regularized Mamba Architecture for Spectral-Spatial Hyperspectral Image Classification with Adaptive Gated Fusion}

\author{
\begin{minipage}{\textwidth}
\centering

\begin{tabular*}{\textwidth}{@{\extracolsep{\fill}}ccc@{}}
    \begin{minipage}[t]{0.28\textwidth}
        \centering
        \textbf{Parthiv Sen}\\
        \href{mailto:22b1055@iitb.ac.in}{22b1055@iitb.ac.in}
    \end{minipage}
    &
    \begin{minipage}[t]{0.28\textwidth}
        \centering
        \textbf{Sadia Hussain}\\
        \href{mailto:20004784@iitb.ac.in}{20004784@iitb.ac.in}
    \end{minipage}
    &
    \begin{minipage}[t]{0.28\textwidth}
        \centering
        \textbf{Biplab Banerjee}\\
        \href{mailto:bbanerjee@iitb.ac.in}{bbanerjee@iitb.ac.in}
    \end{minipage}
\end{tabular*}

\vspace{10pt}

\textit{Indian Institute of Technology Bombay, Mumbai, India}

\end{minipage}

\thanks{P. Sen is a B.Tech. student, S. Hussain is a Postdoctoral Researcher, and B. Banerjee is a Professor, all with the Indian Institute of Technology Bombay, India.}
}

\maketitle

\begin{strip}
    \centering
    \includegraphics[width=\textwidth]{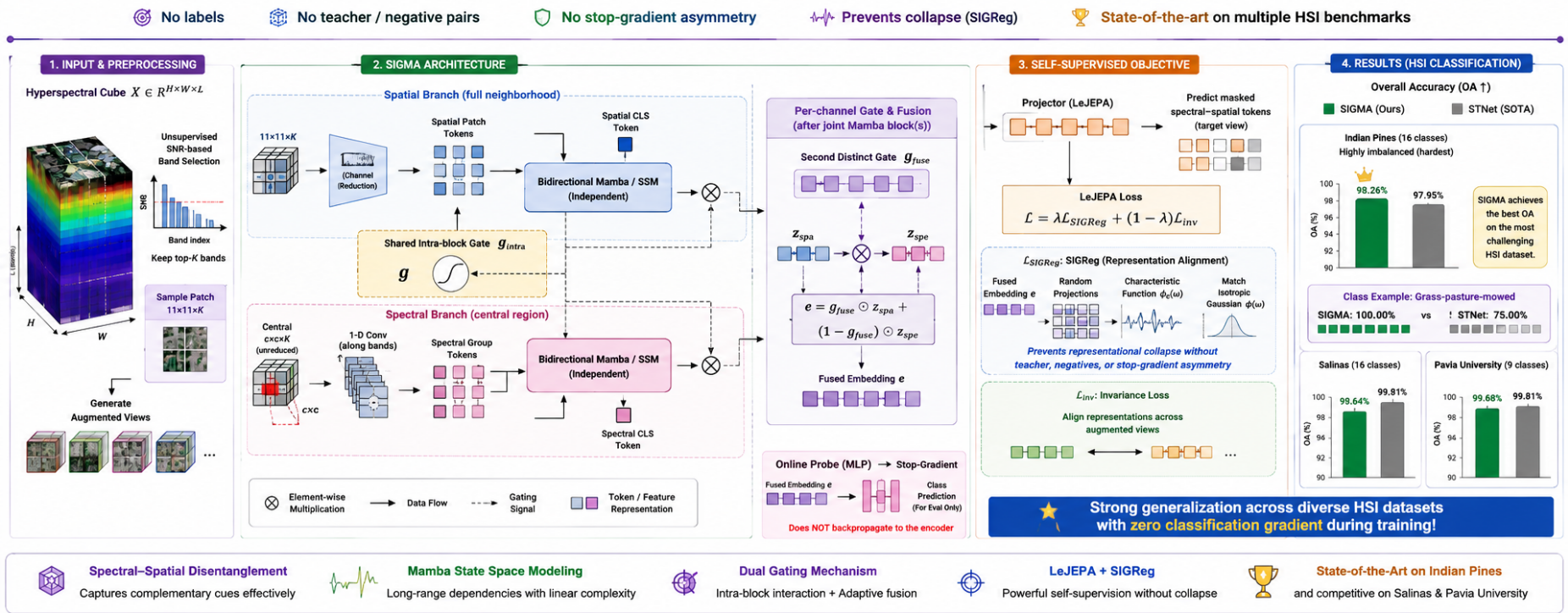}
\end{strip}

\begin{abstract}
Hyperspectral image classification (HSIC) is fundamentally constrained by the scarcity and cost of pixel-level labels relative to the high dimensionality and spectral redundancy of the data, yet nearly all recent architectural advances --- convolutional, transformer-based, and most recently Mamba-based state-space models --- remain purely supervised and consume large fractions of the available labels for training. We introduce \textbf{SIGMA}, a self-supervised dual-branch spectral-spatial Mamba encoder for HSIC that decouples spatial and spectral tokenization and hierarchically fuses the two representations through two complementary learnable gates -- one coupling the streams at every encoder block, one performing the final fusion -- and is pretrained end-to-end with the LeJEPA joint-embedding predictive framework. In place of the teacher networks, stop-gradient asymmetries, and negative-pair mining that heuristic self-supervised methods rely on to avoid representational collapse, SIGMA is regularized with SIGReg, a provable isotropic-Gaussian regularizer that matches the embedding distribution to a standard Gaussian via random-projection characteristic-function matching, governed by a single interpretable trade-off coefficient $\lambda$. An online multilayer-perceptron probe, trained on stop-gradient embeddings, monitors classification quality throughout pretraining without influencing the encoder. Under an identical 30\%-train / 70\%-test stratified protocol, we benchmark SIGMA against five supervised baselines spanning SVM, CNN (HybridSN), transformer (FactoFormer), and Mamba-based (S$^2$Mamba, STNet) paradigms on the Indian Pines, Salinas, and Pavia University benchmarks. SIGMA attains the best overall accuracy on Indian Pines (98.26\%, versus 97.95\% for the strongest supervised baseline) and remains within 1.2 percentage points of the best baseline on Salinas and Pavia University, both of which are near-saturated benchmarks on which every method already exceeds 95\% OA. We further ablate the number of joint Mamba blocks and the SIGReg--invariance trade-off $\lambda$ on Indian Pines. Our results indicate that provable-collapse-avoidance self-supervised pretraining is a competitive, and on harder, label-scarce benchmarks a preferable, alternative to purely supervised HSIC training.
\end{abstract}


\section{Introduction}

Hyperspectral sensors record hundreds of narrow, contiguous spectral bands per pixel, giving each pixel a near-continuous reflectance signature that is often distinctive enough to discriminate materials that are visually identical in RGB imagery. This property has made hyperspectral image classification (HSIC) a core tool in precision agriculture, mineral exploration, and land-cover monitoring. It has also made HSIC a persistently difficult learning problem: the same high spectral dimensionality that makes fine-grained discrimination possible also produces the curse of dimensionality, strong redundancy between adjacent bands, and pixel-level ground-truth annotation that is expensive enough that benchmark datasets typically contain only a few thousand labeled pixels, often distributed across a long tail of severely underrepresented classes.

Architectural progress on HSIC has largely tracked the broader trajectory of computer vision. Early convolutional approaches processed spatial and spectral information with dedicated convolutional stacks, exemplified by HybridSN's hybrid 3-D/2-D convolutional hierarchy \cite{roy2020hybridsn}. The transformer era introduced global receptive fields over spectral sequences and spatial patches, with SpectralFormer \cite{hong2022spectralformer} and the spectral--spatial feature tokenization transformer SSFTT \cite{sun2022ssftt} among the most widely adopted, and FactoFormer \cite{mohamed2024factoformer} further factorizing spatial and spectral self-attention with dedicated self-supervised pretraining for each factor. Because self-attention scales quadratically with sequence length, and hyperspectral patches produce long sequences along either the spatial or spectral axis, a third wave of architectures has recently adopted selective structured state-space models (Mamba \cite{gu2023mamba}, building on S4 \cite{gu2022s4}) to obtain long-range spatial-spectral modeling at linear complexity: S$^2$Mamba \cite{wang2024s2mamba} scans spatial and spectral axes with dedicated state-space modules fused by a learned spatial-spectral mixture gate, and STNet \cite{li2025stnet} decouples spatial and spectral attention inside a transformer block with two complementary gating mechanisms. A recurring theme across this progression --- and one SIGMA inherits directly --- is that \emph{adaptively gating} the contribution of spatial versus spectral evidence, rather than concatenating or averaging it, consistently improves fusion quality.

Every one of these architectures, however, is trained purely supervised, typically consuming 10--60\% of all labeled pixels for gradient updates. This is at odds with the practical reality of hyperspectral annotation: an expert must label pixels one field campaign at a time, and the labeled fraction available for a new scene is rarely under the analyst's control. Self-supervised pretraining, which learns representations from unlabeled pixels before a lightweight supervised readout, is the natural response to this constraint, but has seen comparatively little adoption in HSIC beyond masked-image-modeling pretraining local to a single architecture (e.g. FactoFormer's masked spectral/spatial pretraining \cite{mohamed2024factoformer}). Joint-embedding self-supervised methods more broadly --- from contrastive learning to I-JEPA's representation-space prediction \cite{assran2023ijepa} --- have historically required a delicate combination of heuristics (momentum teacher encoders, stop-gradient asymmetry between views, carefully tuned negative-pair mining or masking strategies) to avoid the trivial solution of collapsing every input to a constant embedding. LeJEPA \cite{balestriero2025lejepa} recently replaced this heuristic machinery with SIGReg, a single regularizer with a provable guarantee against collapse: it matches the distribution of embeddings, projected onto random one-dimensional directions, to a standard isotropic Gaussian, using the Epps--Pulley empirical-characteristic-function test \cite{epps1983test} and the Cram\'er--Wold principle that agreement on every 1-D projection implies agreement on the full joint distribution. The result requires no teacher network, no stop-gradient asymmetry, and no negative pairs --- only a single interpretable trade-off hyperparameter $\lambda$ between SIGReg and a cross-view invariance term.

This paper asks whether that simplification carries over to hyperspectral data, where the useful invariances (illumination, minor spectral jitter, small spatial shifts) differ substantially from natural images. We introduce \textbf{SIGMA}, which, to the best of our knowledge, is among the first applications of the LeJEPA/SIGReg framework to hyperspectral image classification. Concretely, we contribute:
\begin{itemize}
\item A dual-branch spectral-spatial tokenizer that embeds a full spatial neighborhood and a spectrally-grouped central column separately, each with its own fixed positional encoding, processed by independent per-stream bidirectional Mamba blocks that are coupled, at every block, only through a shared multiplicative gate.
\item Two complementary learnable gates -- an intra-block gate that lets the spatial and spectral streams modulate each other's channel-wise salience at every layer without merging them, and a single outer per-channel sigmoid gate that performs the actual fusion into one embedding at the end of the encoder -- continuing the gating trend observed in S$^2$Mamba and STNet but applied here to a self-supervised, rather than purely supervised, encoder.
\item An SNR-based unsupervised band-selection preprocessing step, applied before tokenization, that removes the noisiest bands using a differencing-based per-band signal-to-noise estimate.
\item A comprehensive, identically-protocoled comparison against five supervised baselines spanning SVM, CNN, transformer, and two Mamba-based architectures on Indian Pines, Salinas, and Pavia University, together with an ablation over encoder depth and the SIGReg trade-off $\lambda$.
\end{itemize}

\section{Related Work}

\subsection{Hyperspectral Image Classification}
Classical HSIC pipelines paired hand-crafted or dimensionality-reduced spectral features with shallow classifiers such as the support vector machine \cite{cortes1995svm}, which remains a strong and fully supervised baseline precisely because it requires no spatial context and is largely insensitive to the number of spectral bands. Deep supervised methods subsequently moved through three architectural families. \emph{Convolutional} methods jointly exploit spatial and spectral structure with 3-D and 2-D convolutions; HybridSN \cite{roy2020hybridsn} is a representative hybrid design that reduces the computational cost of a pure 3-D-CNN by handing off to 2-D convolutions after an initial 3-D spectral-spatial stage. \emph{Transformer} methods replace local convolutional receptive fields with global self-attention, either across spectral tokens (SpectralFormer \cite{hong2022spectralformer}), across jointly tokenized spectral-spatial features (SSFTT \cite{sun2022ssftt}), or across two dedicated, separately pretrained spatial and spectral transformer branches (FactoFormer \cite{mohamed2024factoformer}). \emph{State-space} methods are the most recent family: S$^2$Mamba \cite{wang2024s2mamba} applies a patch cross-scanning module and a bi-directional spectral scanning module, fused with a learned spatial-spectral mixture gate, while STNet \cite{li2025stnet} instead decouples spatial and spectral \emph{attention} inside a single transformer block and regulates their fusion with two complementary gates -- one over the attention flow and one inside the feed-forward transformation. SIGMA's gated fusion of two Mamba-based branches is closest in spirit to this last family, but differs in training paradigm: S$^2$Mamba, STNet, HybridSN, and FactoFormer are all trained purely (or, for FactoFormer, partially) supervised on the target labels, whereas SIGMA's encoder never receives a classification gradient at all.

\subsection{State Space Models}
Structured state-space models (S4 \cite{gu2022s4}) reformulate sequence modeling as a linear time-invariant dynamical system, giving sub-quadratic complexity in sequence length. Mamba \cite{gu2023mamba} makes the state-space parameters input-dependent (a selective scan), closing much of the quality gap to self-attention while retaining linear-time inference. This combination of long-range context and linear complexity is particularly well suited to hyperspectral data, where a single pixel's spectral vector can span hundreds of bands; both S$^2$Mamba and our spectral branch's joint Mamba blocks exploit exactly this property to scan across bands without the quadratic cost self-attention would incur at the same sequence length.

\subsection{Self-Supervised and Joint-Embedding Predictive Learning}
Joint-embedding self-supervised methods train an encoder so that different views of the same input map to similar representations, while avoiding the collapse to a constant output. Contrastive methods avoid collapse using negative pairs; non-contrastive regularization-based methods such as VICReg \cite{bardes2022vicreg} instead penalize the variance and covariance structure of the embedding batch directly. I-JEPA \cite{assran2023ijepa} predicts the representation of masked target blocks from a visible context block using a momentum-averaged teacher encoder and an asymmetric stop-gradient, following the joint-embedding predictive architecture (JEPA) philosophy of predicting in representation space rather than pixel space. LeJEPA \cite{balestriero2025lejepa} shows that the heuristic scaffolding common to these methods -- teacher networks, stop-gradient asymmetry, and carefully tuned masking or augmentation strength -- can be replaced by a single provable regularizer, SIGReg, that matches embeddings to an isotropic Gaussian distribution via random-projection characteristic-function matching \cite{epps1983test}, trading a single interpretable coefficient $\lambda$ against a cross-view invariance loss. Our spatial-branch positional embedding follows the fixed sinusoidal convention introduced for masked autoencoding by MAE \cite{he2022mae}, and our overall transformer building blocks (multi-head self-attention, pre-norm residual blocks) follow the original Transformer \cite{vaswani2017attention} and Vision Transformer \cite{dosovitskiy2021vit} designs. To our knowledge, SIGMA is the first architecture to combine a dual-branch spectral-spatial Mamba encoder with the LeJEPA/SIGReg self-supervised framework for HSIC.

\section{Proposed Method}
\label{sec:architecture}

\begin{figure*}
\centering
\includegraphics[width=0.9\textwidth]{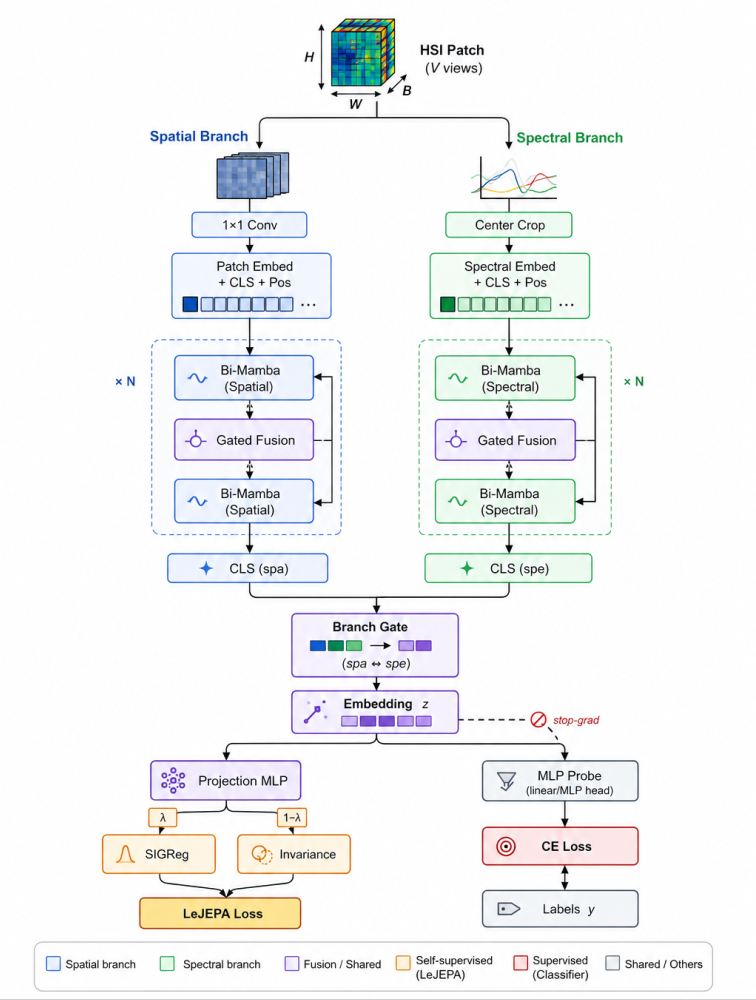}
\caption{Overview of the LeJEPA spectral--spatial Mamba framework for hyperspectral image classification. Each HSI patch is expanded into $V$ augmented views and processed by two parallel branches: a spatial branch ($1\times1$-conv dimensionality reduction $\rightarrow$ patch embedding with a spatial CLS token) and a spectral branch (center-region crop $\rightarrow$ spectral patch embedding with a spectral CLS token). The two token sequences pass through $N$ stacked spectral--spatial Mamba blocks, each containing a bidirectional Mamba (SSM) encoder per branch coupled by an intra-block gated-fusion unit that modulates both streams. After the final block, the spatial and spectral CLS tokens are combined by a learned branch gate to form the joint embedding $z$. From $z$, two heads operate in parallel: (i) a projection MLP feeds the LeJEPA self-supervised objective, combining a SIGReg distributional-regularization term (weight $\lambda$) and a cross-view invariance term (weight $1-\lambda$) to train the encoder without labels; and (ii) a stop-gradient MLP probe is trained with cross-entropy against the ground-truth labels for classification.}
\label{fig:arch}
\end{figure*}

Figure~\ref{fig:arch} illustrates the full SIGMA training pipeline. Given a labeled hyperspectral cube, we extract a $P\times P\times B$ patch centered on each pixel of interest (we use $P{=}11$, matching the patch size used across all Mamba/transformer baselines in our experiments), generate $V$ stochastically augmented views of that patch, and pass each view independently through a shared dual-branch encoder. The encoder's fused embedding feeds two heads: a projector, whose output is regularized by the LeJEPA self-supervised objective across the $V$ views, and an online linear/MLP probe, trained on a stop-gradient copy of the embedding, that supervises nothing in the encoder but reports classification quality throughout pretraining.

\subsection{Preprocessing and Multi-View Augmentation}
Each raw hyperspectral cube is first reduced to its most informative bands by an unsupervised, per-band signal-to-noise estimate: the noise variance of band $k$ is estimated from the variance of first-order spatial differences along one image axis, $\sigma^2_{\text{noise},k} = \tfrac{1}{2}\operatorname{Var}[\,x_{i+1,\cdot,k} - x_{i,\cdot,k}\,]$, the signal variance $\sigma^2_{\text{sig},k}$ is the raw per-band pixel variance, and any band with $\mathrm{SNR}_k = \sigma^2_{\text{sig},k}/\sigma^2_{\text{noise},k} \le 2$ is discarded (falling back to the 10 highest-SNR bands if fewer than 10 pass the threshold, so the pipeline never degenerates to an empty band set). The retained cube is standardized per band (zero mean, unit variance) and padded with reflect-mode padding so that every pixel, including those at the image border, has a full $P\times P$ neighborhood. For self-supervised pretraining, each training patch is expanded into $V$ views by composing spatial transforms (horizontal/vertical flip, $90^\circ$ rotation, cutout) with spectral transforms (multiplicative jitter, per-band scaling and dropout, a contiguous spectral masking window, three-tap spectral smoothing, and additive noise); evaluation patches use a single, unaugmented view.

\subsection{Dual-Branch Tokenization}
The spatial branch first reduces the (post band-selection) channel count to $C_h$ hidden channels with two $1\!\times\!1$ convolution-BatchNorm-ReLU stages, then applies a $1\times1$-stride patch embedding across the full $P\times P$ spatial extent, producing $P^2$ tokens of dimension $d{=}256$. These are augmented with a fixed (non-learned) 2-D sinusoidal-cosine positional embedding in the convention of MAE \cite{he2022mae}, and a learnable spatial class token is appended to the sequence.

The spectral branch instead extracts a small central column of size $c\times c$ ($c \ll P$) directly from the (unreduced) normalized cube, flattens it to a $c^2$-channel signal, and applies a 1-D convolution whose kernel slides over the band axis with stride and kernel size $s$: this jointly mixes the small $c\times c$ neighborhood and groups every $s$ consecutive bands into one token, yielding $\lceil B/s \rceil$ tokens of dimension $d$. A fixed 1-D sinusoidal positional embedding, in the original Transformer convention \cite{vaswani2017attention} (distinct from the spatial branch's 2-D MAE-style grid \cite{he2022mae}), and a learnable spectral class token are appended in the same manner as the spatial branch. Because this branch sees only a small spatial neighborhood but the entire spectral range, and the spatial branch sees the reverse, the two branches are complementary by construction.

\subsection{Joint Spectral-Spatial Mamba Blocks}
\label{sec:joint_blocks}
Each of the $\mathit{depth}$ joint spectral-spatial blocks processes the two token streams with two \emph{independent} bidirectional Mamba sub-blocks -- one per stream, with separately initialized parameters and no attention or state passed between them -- and then couples the streams only through a shared multiplicative gate. Concretely, writing a generic bidirectional sub-block as $\mathrm{BiSSM}(\cdot)$: within each sub-block, the (layer-normalized) token sequence is passed once through a single selective-scan module $\mathrm{SSM}(\cdot)$ \cite{gu2023mamba} in forward order, and once more, with the \emph{same} shared weights, in reverse token order (the class token, always last in the sequence, is held out of the reversal so it still attends to every position last, on both passes); the two directions' outputs are averaged and added back as a residual:
\begin{equation}
\mathrm{BiSSM}(x) = \big(\mathrm{SSM}(\mathrm{LN}(x)) + \mathrm{rev}[\mathrm{SSM}(\mathrm{rev}[\mathrm{LN}(x)])]\big)/2 + x,
\label{eq:bissm}
\end{equation}
where $\mathrm{rev}[\cdot]$ reverses all but the class-token position. Each block applies $x_{\text{spa}} \leftarrow \mathrm{BiSSM}_{\text{spa}}(x_{\text{spa}})$ and $x_{\text{spe}} \leftarrow \mathrm{BiSSM}_{\text{spe}}(x_{\text{spe}})$ with two separate $\mathrm{BiSSM}$ instances, then computes a single per-channel gate from a summary of \emph{both} updated streams -- the spatial token nearest the patch center, $z_{\text{spa}}^{\text{ctr}}$, and the spectral tokens' mean, $\overline{z_{\text{spe}}}$ -- and uses it to rescale \emph{both} streams multiplicatively:
\begin{align}
s &= \sigma\!\Big(W \tfrac{1}{2}\big(z_{\text{spa}}^{\text{ctr}} + \overline{z_{\text{spe}}}\big)\Big) \in (0,1)^d, \label{eq:localgate}\\
x_{\text{spa}} &\leftarrow x_{\text{spa}} \odot s, \qquad x_{\text{spe}} \leftarrow x_{\text{spe}} \odot s.
\end{align}
This gate is thus not a convex mixture that blends the two streams into one (that role is reserved for the separate, final gate of Section~\ref{sec:gated_fusion}); rather, at every block it lets each stream's aggregate state modulate the channel-wise salience of \emph{both} streams going into the next block, giving the two otherwise-independent state-space scans their only opportunity to inform one another before the next block's scan. Because each selective scan is linear in sequence length, this repeated coupling remains inexpensive even though the spatial stream alone already contributes $P^2{+}1$ tokens. The selective-scan primitive itself follows the S6 parameterization of Mamba \cite{gu2023mamba} (input-dependent $\Delta, B, C$, a diagonal state matrix with S4D-real initialization \cite{gu2022s4}, and a skip connection), computed with the official \texttt{mamba\_ssm} selective-scan kernel, but omits the short causal depthwise convolution present in the canonical Mamba block, relying on the bidirectional scan itself for local context.

\subsection{Adaptive Gated Fusion}
\label{sec:gated_fusion}
After the final joint block, each branch's class token is independently layer-normalized to $z_{\text{spa}}, z_{\text{spe}} \in \mathbb{R}^d$. A \emph{second}, separate learnable weight vector $w\in\mathbb{R}^d$ -- distinct from the per-block gate of Eq.~\ref{eq:localgate}, which never blends the streams -- defines a per-channel gate $g=\sigma(w)\in(0,1)^d$, and the fused embedding is the convex combination
\begin{equation}
e = g \odot z_{\text{spa}} + (1-g)\odot z_{\text{spe}},
\label{eq:gate}
\end{equation}
where $\odot$ is the Hadamard product. SIGMA therefore uses two complementary gates, echoing the two-gate designs of S$^2$Mamba and STNet noted in Section~II-A: an intra-block gate (Eq.~\ref{eq:localgate}) that lets the two streams modulate each other's salience at every layer without merging them, and this single outer gate that performs the actual spatial/spectral mixture exactly once, at the end of the encoder. Because $g$ is per-channel rather than a single scalar, different embedding dimensions can rely on spatial or spectral evidence to different degrees, rather than sharing one global mixing ratio; a channel-averaged $\bar g$ consistently between $0.50$ and $0.55$ across every run we logged (Table~\ref{tab:main_results} and the ablation of Section~\ref{sec:ablation}) indicates that both branches remain informative throughout training rather than one branch being driven to irrelevance.

\subsection{LeJEPA Self-Supervised Objective}
The fused embedding $e$ is projected by a three-layer batch-normalized MLP ($256\!\to\!1024\!\to\!1024\!\to\!d_p$) to $z\in\mathbb{R}^{d_p}$. Writing $z_v$ for view $v$'s projection of a given patch, the \emph{invariance} term pulls every view toward the per-sample mean across the $V$ views,
\begin{equation}
\mathcal{L}_{\mathrm{inv}} = \frac{1}{V}\sum_{v=1}^{V} \Big\| z_v - \tfrac{1}{V}\textstyle\sum_{v'} z_{v'} \Big\|_2^2 .
\end{equation}
To prevent the trivial solution $z_v \equiv \mathrm{const}$ that minimizes $\mathcal{L}_{\mathrm{inv}}$ alone, SIGReg regularizes the \emph{distribution} of $z$ toward an isotropic standard Gaussian. A fixed random matrix $A\in\mathbb{R}^{d_p\times M}$ with unit-norm columns projects $z$ onto $M$ random directions; for each projection $j$ and a fixed set of $K$ knots $t_1,\dots,t_K$, the empirical characteristic function of the projected values is compared to that of a standard normal ($\varphi(t)=e^{-t^2/2}$, which is real-valued, so the target imaginary part is zero) using an Epps--Pulley-style \cite{epps1983test} weighted quadrature error:
\begin{equation}
\mathcal{L}_{\mathrm{SIGReg}} = \frac{1}{M}\sum_{j=1}^{M}\sum_{k=1}^{K} u_k \Big[\big(\overline{\cos}_{jk}-\varphi(t_k)\big)^2 + \overline{\sin}_{jk}^{\,2}\Big],
\end{equation}
where $\overline{\cos}_{jk}=\mathbb{E}[\cos(t_k\, z^{(j)})]$ and $\overline{\sin}_{jk}=\mathbb{E}[\sin(t_k\, z^{(j)})]$ are empirical means over the batch for projection $j$, and $u_k$ are composite-trapezoidal quadrature weights over $t\in[0,3]$. Because matching all $M$ one-dimensional projections of $z$ to a standard Gaussian implies (via the Cram\'er--Wold principle, in the limit $M\to\infty$) that $z$ itself is isotropic Gaussian, this term provably prevents collapse without a teacher network, stop-gradient asymmetry between views, or negative pairs. The total self-supervised loss is
\begin{equation}
\mathcal{L}_{\mathrm{LeJEPA}} = \lambda\, \mathcal{L}_{\mathrm{SIGReg}} + (1-\lambda)\,\mathcal{L}_{\mathrm{inv}},
\label{eq:lejepa}
\end{equation}
with $\lambda\in(0,1)$ the sole trade-off hyperparameter, ablated in Section~\ref{sec:ablation}.

\subsection{Online Probe and Total Objective}
An online MLP probe (LayerNorm--GELU MLP with a residual connection and a linear classification head) is trained with cross-entropy on a \emph{stop-gradient} copy $e_{\mathrm{sg}}$ of the fused embedding against the available labels $y$: $\mathcal{L}_{\mathrm{CE}} = \mathrm{CE}(\mathrm{probe}(e_{\mathrm{sg}}), y)$. The encoder and probe are optimized jointly, $\mathcal{L} = \mathcal{L}_{\mathrm{LeJEPA}} + \mathcal{L}_{\mathrm{CE}}$, with a single backward pass; because $e_{\mathrm{sg}}$ carries no gradient, the encoder is updated \emph{only} by $\mathcal{L}_{\mathrm{LeJEPA}}$, and the probe's classification signal never leaks into the self-supervised representation. This lets us track classification accuracy throughout pretraining as a diagnostic without turning the encoder into a supervised model.

\section{Datasets}

We evaluate on the three hyperspectral benchmarks most widely used in the HSIC literature (also used by every baseline in Section~\ref{sec:experiments}), summarized in Table~\ref{tab:datasets} and sourced from the GIC hyperspectral scenes repository \cite{gic_hsi_scenes}.

\textbf{Indian Pines (IP)} was acquired by the AVIRIS sensor over a mixed agricultural/forested site in north-western Indiana. Of the original 220 spectral bands (400--2500\,nm), 20 water-absorption and low-SNR bands are conventionally removed, leaving 200. The $145\times145$-pixel scene (20\,m ground sample distance) is labeled into 16 land-cover classes, several of which are severely underrepresented (e.g. Oats and Grass-Pasture-Mowed each have on the order of only a few dozen labeled pixels in total), making IP the most class-imbalanced and, in our experiments, the most difficult of the three benchmarks.

\textbf{Salinas (SA)} was likewise acquired by AVIRIS, over the Salinas Valley, California, at a much finer 3.7\,m ground sample distance, giving a $512\times217$-pixel scene. As with Indian Pines, 20 water-absorption bands are removed from the original 224, leaving 204. Its 16 classes (vegetables, bare soils, and vineyard fields) are comparatively well separated spectrally and spatially, and Salinas is widely regarded as a near-saturated benchmark on which most modern methods exceed 99\% OA.

\textbf{Pavia University (UP)} was acquired by the ROSIS sensor over the University of Pavia campus, Italy, at 1.3\,m ground sample distance, giving a $610\times340$-pixel scene with 103 spectral bands (430--860\,nm) and 9 urban land-cover classes (asphalt, meadows, gravel, trees, metal sheets, bare soil, bitumen, bricks, shadows).

\begin{table}[!t]
\centering
\caption{Summary of the three hyperspectral benchmarks.}
\label{tab:datasets}
\resizebox{\columnwidth}{!}{%
\begin{tabular}{lccccc}
\toprule
Dataset & Sensor & Size (px) & Bands & GSD (m) & Classes \\
\midrule
Indian Pines & AVIRIS & $145\times145$ & 200 & 20.0 & 16 \\
Salinas      & AVIRIS & $512\times217$ & 204 & 3.7  & 16 \\
Pavia Univ.  & ROSIS  & $610\times340$ & 103 & 1.3  & 9  \\
\bottomrule
\end{tabular}}
\end{table}

\section{Experiments}
\label{sec:experiments}

\subsection{Protocol and Implementation Details}
All methods, including SIGMA's online probe, use an identical stratified per-class train/test split: 30\% of each class's pixels (with a floor of at least 5 pixels per class regardless of class size) are drawn for training, seeded identically (seed $=0$) across every method, and the remaining 70\% form the test set. Patch size is fixed at $11\times11$ for every method for which patch size is not architecturally constrained (SIGMA, STNet, FactoFormer); HybridSN's hard-coded flattening layer instead constrains it to a patch size of 25 and a mandatory 30-component PCA reduction, and S$^2$Mamba operates pixel-wise (patch size 1) by design. Batch size is fixed at 32 across all neural baselines. Table~\ref{tab:main_results} reports each baseline's own paper/repository-default optimizer, learning rate, and epoch budget, since these are architecturally-tuned choices we do not override. SIGMA's encoder is trained with AdamW ($\mathrm{lr}=3\times10^{-4}$, weight decay $10^{-2}$ on all parameters except the fusion gate, which uses $\mathrm{lr}=10^{-3}$ and no weight decay) under a linear-warmup-then-cosine schedule, while the online probe uses a separate, independently-scheduled AdamW ($\mathrm{lr}=8\times10^{-4}$, weight decay $10^{-3}$ for Indian Pines) so that the probe does not have to track a periodically-shifting encoder representation under a shared schedule. We use $V=8$ augmented views, projector dimension $d_p=256$, hidden width $C_h=32$, and a single joint Mamba block (depth $=1$; see Section~\ref{sec:ablation}), training for up to 1500 epochs with the reported checkpoint selected by peak probe OA (epoch 1170 for Indian Pines, 1045 for Salinas, and 1338 for Pavia University). The SIGReg/invariance trade-off $\lambda$ is tuned per dataset (0.65 / 0.45 / 0.55 for IP / SA / UP respectively); we ablate this choice in Section~\ref{sec:ablation}.

\subsection{Comparative Results}
Table~\ref{tab:main_results} compares SIGMA against SVM \cite{cortes1995svm}, HybridSN \cite{roy2020hybridsn}, S$^2$Mamba \cite{wang2024s2mamba}, FactoFormer \cite{mohamed2024factoformer}, and STNet \cite{li2025stnet} under the identical protocol above. SIGMA attains the best overall accuracy on Indian Pines (98.26\% OA, 97.69\% AA, $\kappa{=}0.9802$), improving on the strongest supervised baseline (STNet, 97.95\% OA) by 0.31 points despite its encoder never receiving a single classification gradient. On Salinas and Pavia University, SIGMA is competitive but not best: STNet remains strongest on both (99.75\% and 99.81\% OA respectively), with SIGMA second or third (98.64\% on Salinas, behind STNet and HybridSN; 99.68\% on Pavia University, ahead of every baseline except STNet). We read this pattern as a ceiling effect rather than a weakness specific to self-supervision: Salinas and Pavia University are comparatively low-noise, spectrally well-separated scenes on which \emph{every} method in Table~\ref{tab:main_results} except SVM and S$^2$Mamba already exceeds 99\% OA, leaving little headroom for any representation-learning improvement to manifest as accuracy. Indian Pines, by contrast, combines the smallest scene, the most severe class imbalance, and the lowest ceiling of the three benchmarks (the strongest supervised baseline trails Salinas/Pavia University performance by roughly two points), which is exactly the label-scarce, harder-classification regime in which a self-supervised representation pretrained without ever overfitting to the (scarce) hard-to-classify rare classes would be expected to help most.

\begin{table*}[!t]
\centering
\caption{Comparative results (OA / AA / $\kappa$, in \%, $\kappa\times100$) under the identical 30\% train / 70\% test protocol. Best per column in \textbf{bold}, second-best \underline{underlined}; ties broken in SIGMA's favor.}
\label{tab:main_results}
\begin{tabular}{l ccc ccc ccc}
\toprule
& \multicolumn{3}{c}{Indian Pines} & \multicolumn{3}{c}{Salinas} & \multicolumn{3}{c}{Pavia University} \\
\cmidrule(lr){2-4}\cmidrule(lr){5-7}\cmidrule(lr){8-10}
Method & OA & AA & $\kappa$ & OA & AA & $\kappa$ & OA & AA & $\kappa$ \\
\midrule
SVM \cite{cortes1995svm}                & 83.29 & 77.78 & 80.91 & 94.09 & 97.24 & 93.41 & 95.30 & 93.59 & 93.76 \\
HybridSN \cite{roy2020hybridsn}         & 97.83 & 95.16 & 97.52 & \underline{99.38} & \underline{99.70} & \underline{99.31} & 99.54 & 98.82 & 99.39 \\
S$^2$Mamba \cite{wang2024s2mamba}       & 83.38 & 78.93 & 81.02 & 95.85 & 98.10 & 95.38 & 95.74 & 94.43 & 94.36 \\
FactoFormer \cite{mohamed2024factoformer} & 97.03 & \underline{96.16} & 96.62 & 95.89 & 97.74 & 95.41 & 99.59 & \underline{99.51} & 99.46 \\
STNet \cite{li2025stnet}                & \underline{97.95} & 96.14 & \underline{97.67} & \textbf{99.75} & \textbf{99.87} & \textbf{99.72} & \textbf{99.81} & \textbf{99.74} & \textbf{99.75} \\
\textbf{SIGMA (ours)}                   & \textbf{98.26} & \textbf{97.69} & \textbf{98.02} & 98.64 & 99.03 & 98.48 & \underline{99.68} & 99.48 & \underline{99.58} \\
\bottomrule
\end{tabular}
\end{table*}

\subsection{Per-Class Accuracy}
Tables~\ref{tab:perclass_ip}--\ref{tab:perclass_up} report every method's per-class accuracy on all three benchmarks, with the same 30\%/70\% split and best/second-best styling as Table~\ref{tab:main_results}.

On Indian Pines, SIGMA's single largest margin over STNet is on Grass-pasture-mowed (class 7, one of the two smallest classes in the dataset at 28 total pixels): STNet's weakest class overall (75.0\%) versus a perfect 100.0\% for SIGMA, a $+25.0$-point swing. Every other class differs by at most $\pm2$ points between the two methods, with SIGMA trailing STNet slightly on Corn-mintill ($-1.9$) and Grass-pasture ($-1.8$) and leading slightly on Corn-notill, Woods, and Grass-trees. SIGMA's own weakest class is Oats (92.9\%), well above STNet's weakest (75.0\%), so SIGMA's headline OA advantage on Indian Pines comes primarily from eliminating STNet's single worst-case class rather than from a uniform improvement everywhere.

On Salinas, every method's weakest class is Vinyard-untrained (class 15) \emph{except} SIGMA, whose own weakest class is instead Brocoli-green-weeds-2 (93.06\%) -- SIGMA in fact handles Vinyard-untrained comparatively well (96.46\%, better than SVM, S$^2$Mamba, and FactoFormer). SVM struggles most on this class (69.54\%), and even FactoFormer, otherwise a strong baseline, drops to 76.47\% there, suggesting Vinyard-untrained's known spectral overlap with the neighboring vineyard classes is a harder failure mode for some architectures than others rather than a uniform difficulty spike. On Pavia University, Gravel (class 3) is the weakest class for four of the six methods (SVM, S$^2$Mamba, STNet, and SIGMA), consistent with its well-documented spectral confusion with Self-Blocking Bricks and Bitumen in this scene; SIGMA's Gravel accuracy (97.01\%) is its own weakest point but still comfortably above SVM's (81.84\%) and S$^2$Mamba's (84.29\%).

\begin{table*}[!t]
\centering
\caption{Per-class accuracy (\%) on Indian Pines. Best in \textbf{bold}, second-best \underline{underlined}; ties broken in SIGMA's favor.}
\label{tab:perclass_ip}
\begin{tabular}{l ccc ccc}
\toprule
Class & SVM & HybridSN & S$^2$Mamba & FactoFormer & STNet & SIGMA \\
\midrule
1 Alfalfa & 27.27 & 84.85 & 54.55 & 90.91 & \textbf{93.94} & \underline{93.94} \\
2 Corn-notill & 78.90 & \underline{97.40} & 79.80 & 92.10 & 95.90 & \textbf{97.40} \\
3 Corn-mintill & 74.87 & 98.28 & 70.91 & \textbf{99.14} & \underline{98.45} & 96.56 \\
4 Corn & 68.67 & \textbf{97.59} & 64.46 & \underline{97.59} & 93.98 & 93.37 \\
5 Grass-pasture & 89.09 & \underline{97.05} & 85.84 & 96.17 & \textbf{98.53} & 96.76 \\
6 Grass-trees & 96.67 & 98.83 & 96.87 & 98.63 & \underline{99.22} & \textbf{100.00} \\
7 Grass-pasture-mowed & 75.00 & 70.00 & 55.00 & \underline{85.00} & 75.00 & \textbf{100.00} \\
8 Hay-windrowed & 99.10 & \underline{100.00} & 98.81 & 97.31 & 100.00 & \textbf{100.00} \\
9 Oats & 50.00 & 92.86 & 64.29 & \textbf{100.00} & 92.86 & \underline{92.86} \\
10 Soybean-notill & 73.27 & 95.89 & 77.97 & 97.06 & \underline{97.80} & \textbf{98.09} \\
11 Soybean-mintill & 84.00 & 98.66 & 83.60 & \textbf{99.30} & 98.43 & \underline{98.84} \\
12 Soybean-clean & 77.64 & 91.35 & 74.04 & \textbf{96.63} & \underline{96.63} & 95.91 \\
13 Wheat & \underline{100.00} & 100.00 & 97.92 & 100.00 & 99.31 & \textbf{100.00} \\
14 Woods & 93.45 & \textbf{99.89} & 93.91 & 96.84 & 98.65 & \underline{99.66} \\
15 Bldg-Grass-Trees-Drives & 70.11 & \textbf{100.00} & 77.12 & 94.83 & \underline{99.63} & 99.63 \\
16 Stone-Steel-Towers & 86.36 & \underline{100.00} & 87.88 & 96.97 & 100.00 & \textbf{100.00} \\
\bottomrule
\end{tabular}
\end{table*}

\begin{table*}[!t]
\centering
\caption{Per-class accuracy (\%) on Salinas. Best in \textbf{bold}, second-best \underline{underlined}; ties broken in SIGMA's favor.}
\label{tab:perclass_sa}
\begin{tabular}{l ccc ccc}
\toprule
Class & SVM & HybridSN & S$^2$Mamba & FactoFormer & STNet & SIGMA \\
\midrule
1 Brocoli-green-weeds-1 & \textbf{100.00} & \underline{100.00} & 99.93 & 99.36 & 100.00 & 98.15 \\
2 Brocoli-green-weeds-2 & \textbf{100.00} & \underline{100.00} & 100.00 & 100.00 & 100.00 & 93.06 \\
3 Fallow & 99.64 & \textbf{100.00} & 99.64 & 93.21 & \underline{100.00} & 99.86 \\
4 Fallow-rough-plow & 99.39 & \underline{99.80} & 99.28 & \textbf{99.90} & 99.49 & 99.59 \\
5 Fallow-smooth & 99.41 & \textbf{100.00} & 99.41 & 99.89 & \underline{100.00} & 99.68 \\
6 Stubble & \underline{100.00} & 100.00 & 99.93 & 100.00 & 100.00 & \textbf{100.00} \\
7 Celery & 99.92 & \textbf{100.00} & 99.96 & 99.60 & \underline{100.00} & 99.96 \\
8 Grapes-untrained & 92.38 & 98.39 & 90.57 & 97.29 & \textbf{99.52} & \underline{98.63} \\
9 Soil-vinyard-develop & 99.95 & \underline{100.00} & 99.86 & 100.00 & 100.00 & \textbf{100.00} \\
10 Corn-sen-green-weeds & 98.34 & \underline{99.91} & 98.39 & 99.04 & \textbf{100.00} & 99.91 \\
11 Lettuce-romaine-4wk & \underline{100.00} & 100.00 & 99.60 & 100.00 & 100.00 & \textbf{100.00} \\
12 Lettuce-romaine-5wk & 99.93 & \textbf{100.00} & \underline{100.00} & 100.00 & 100.00 & 99.93 \\
13 Lettuce-romaine-6wk & 99.38 & \textbf{100.00} & 99.53 & 99.69 & \underline{100.00} & 99.53 \\
14 Lettuce-romaine-7wk & 98.66 & \textbf{100.00} & 98.66 & \underline{100.00} & 100.00 & 99.73 \\
15 Vinyard-untrained & 69.54 & \underline{98.25} & 85.59 & 76.47 & \textbf{98.98} & 96.46 \\
16 Vinyard-vert-trellis & 99.29 & 98.81 & 99.21 & 99.37 & \textbf{100.00} & \underline{99.92} \\
\bottomrule
\end{tabular}
\end{table*}

\begin{table*}[!t]
\centering
\caption{Per-class accuracy (\%) on Pavia University. Best in \textbf{bold}, second-best \underline{underlined}; ties broken in SIGMA's favor.}
\label{tab:perclass_up}
\begin{tabular}{l ccc ccc}
\toprule
Class & SVM & HybridSN & S$^2$Mamba & FactoFormer & STNet & SIGMA \\
\midrule
1 Asphalt & 95.84 & \textbf{100.00} & 95.33 & 98.99 & 99.63 & \underline{99.89} \\
2 Meadows & 98.30 & \textbf{100.00} & 98.42 & 99.92 & \underline{100.00} & 99.91 \\
3 Gravel & 81.84 & 97.48 & 84.29 & \underline{99.18} & \textbf{99.80} & 97.01 \\
4 Trees & 96.83 & 99.35 & 96.88 & 99.49 & \underline{99.77} & \textbf{99.95} \\
5 Painted metal sheets & \underline{100.00} & 100.00 & 100.00 & 100.00 & 100.00 & \textbf{100.00} \\
6 Bare Soil & 91.20 & \textbf{99.86} & 94.35 & \underline{99.83} & 99.57 & 99.66 \\
7 Bitumen & 87.22 & 94.84 & 91.19 & \textbf{99.68} & 99.46 & \underline{99.57} \\
8 Self-Blocking Bricks & 91.23 & 99.03 & 89.41 & 98.80 & \textbf{99.61} & \underline{99.30} \\
9 Shadows & 99.85 & 98.79 & \underline{100.00} & 99.70 & 99.85 & \textbf{100.00} \\
\bottomrule
\end{tabular}
\end{table*}

% ============================================================
% Indian Pines
% ============================================================
\begin{figure*}[!t]
\centering
\textbf{Indian Pines}\\[2pt]

\begin{tabular}{cc}
    \begin{minipage}{0.44\textwidth}
        \centering
        \includegraphics[width=\linewidth]{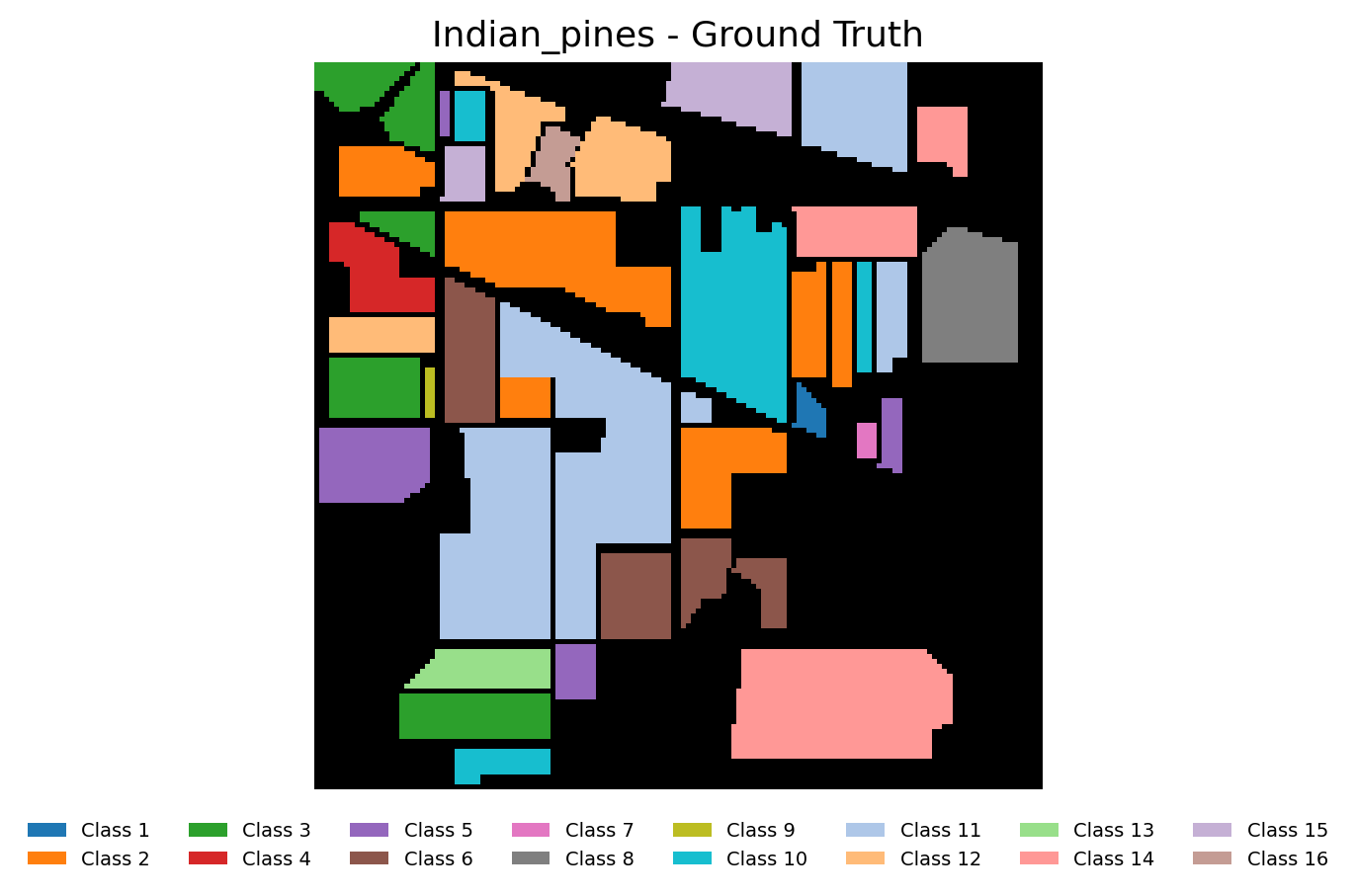}\\[-1pt]
        \small Ground Truth
    \end{minipage}
    &
    \begin{minipage}{0.44\textwidth}
        \centering
        \includegraphics[width=\linewidth]{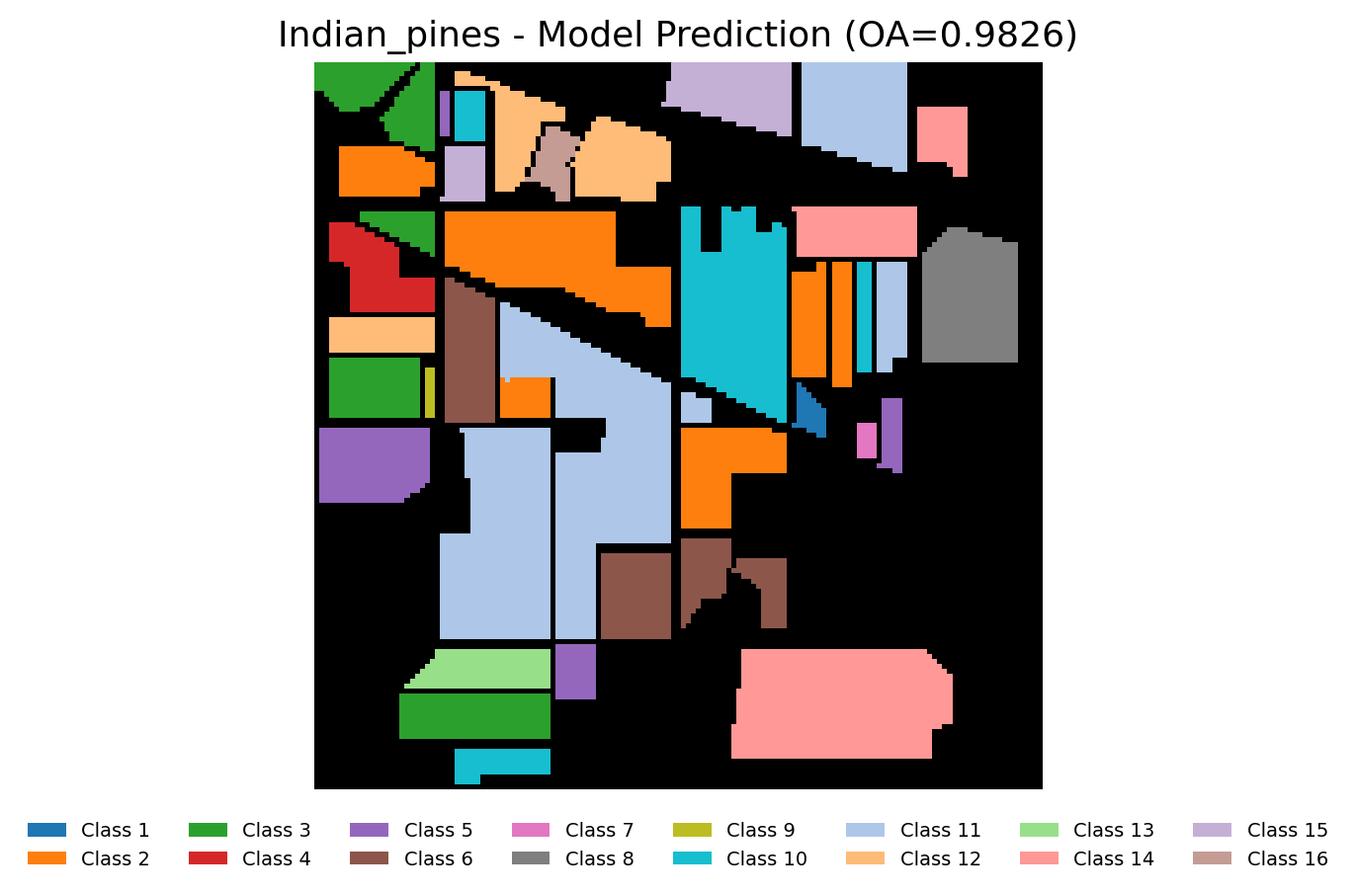}\\[-1pt]
        \small Prediction
    \end{minipage}
\end{tabular}

\caption{Indian Pines classification maps: ground truth (left) and SIGMA prediction (right).}
\label{fig:classmaps_indian}
\end{figure*}

% ============================================================
% Pavia University
% ============================================================
\begin{figure*}[!t]
\centering
\textbf{Pavia University}\\[2pt]

\begin{tabular}{cc}
    \begin{minipage}{0.44\textwidth}
        \centering
        \includegraphics[width=\linewidth]{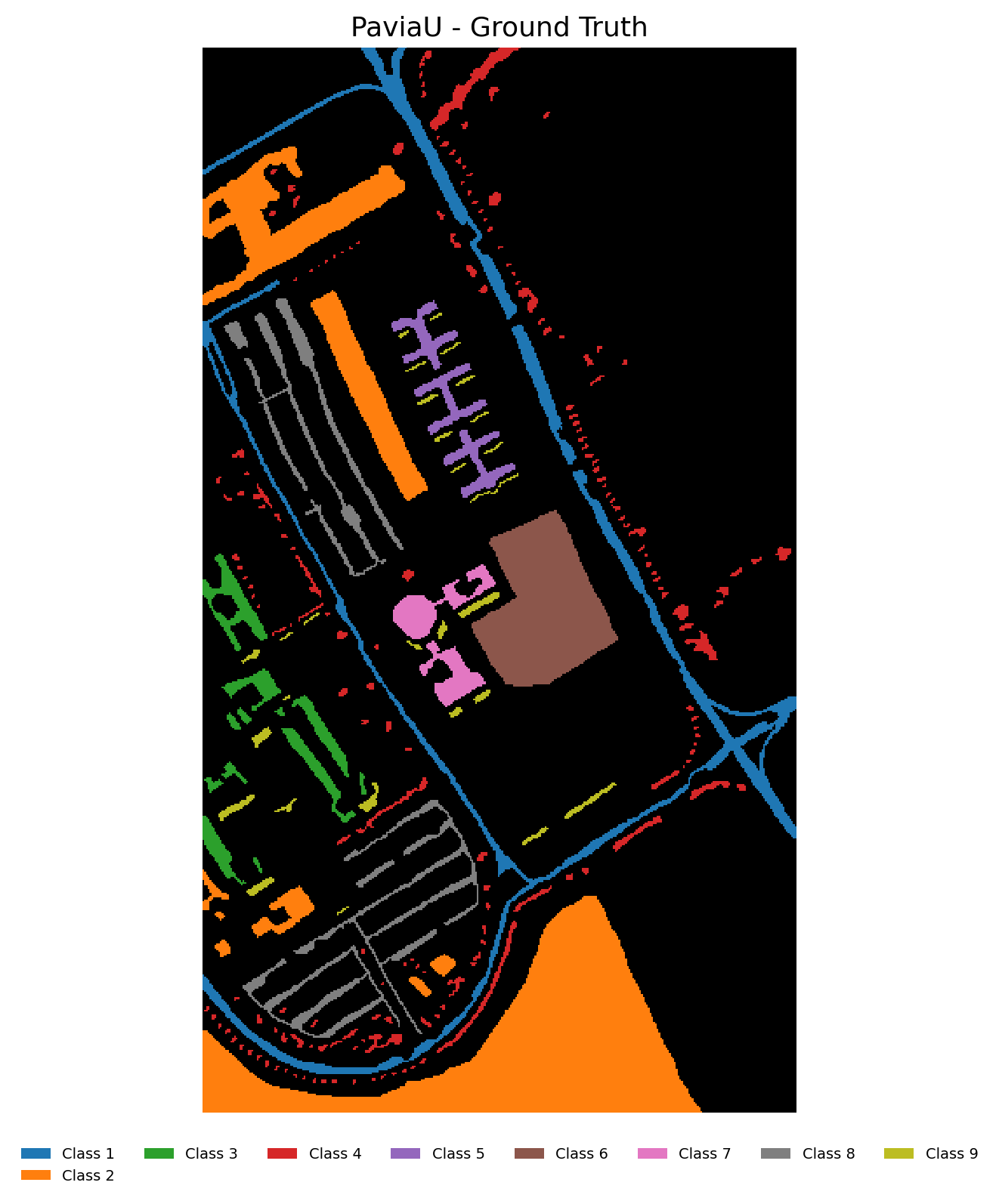}\\[-1pt]
        \small Ground Truth
    \end{minipage}
    &
    \begin{minipage}{0.44\textwidth}
        \centering
        \includegraphics[width=\linewidth]{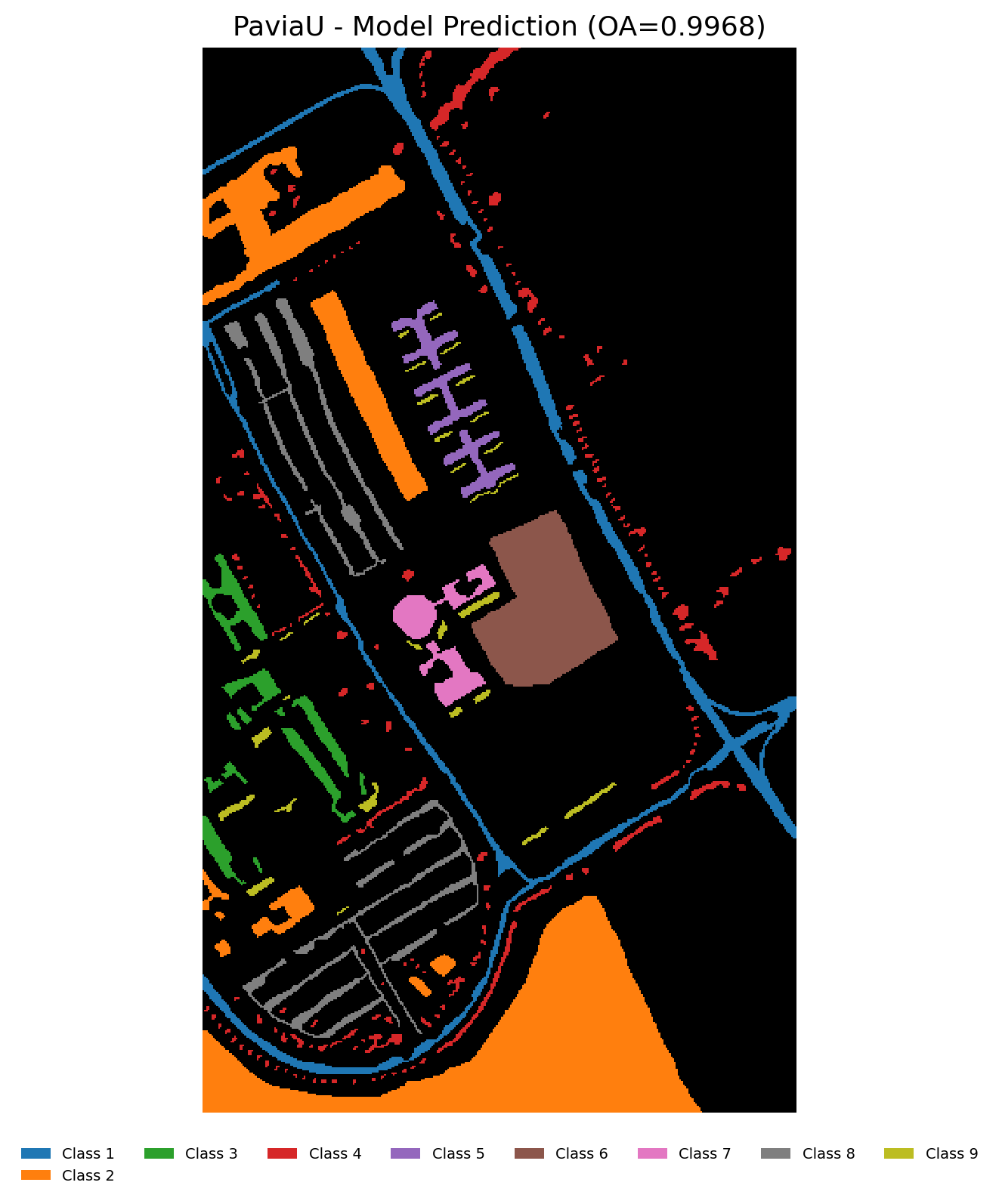}\\[-1pt]
        \small Prediction
    \end{minipage}
\end{tabular}

\caption{Pavia University classification maps: ground truth (left) and SIGMA prediction (right).}
\label{fig:classmaps_pavia}
\end{figure*}

% ============================================================
% Salinas
% ============================================================
\begin{figure*}[!t]
\centering
\textbf{Salinas}\\[2pt]

\begin{tabular}{cc}
    \begin{minipage}{0.44\textwidth}
        \centering
        \includegraphics[width=\linewidth]{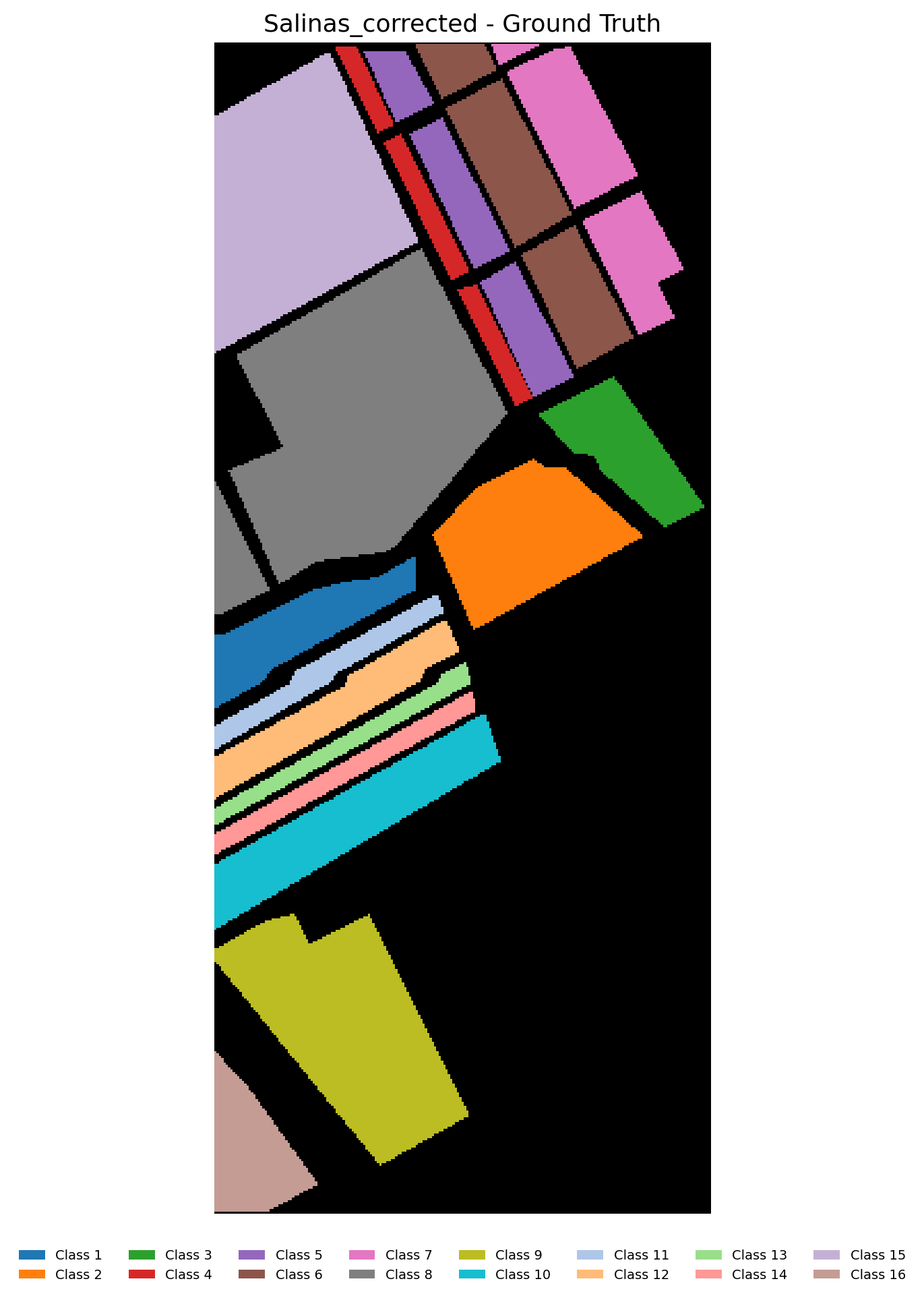}\\[-1pt]
        \small Ground Truth
    \end{minipage}
    &
    \begin{minipage}{0.44\textwidth}
        \centering
        \includegraphics[width=\linewidth]{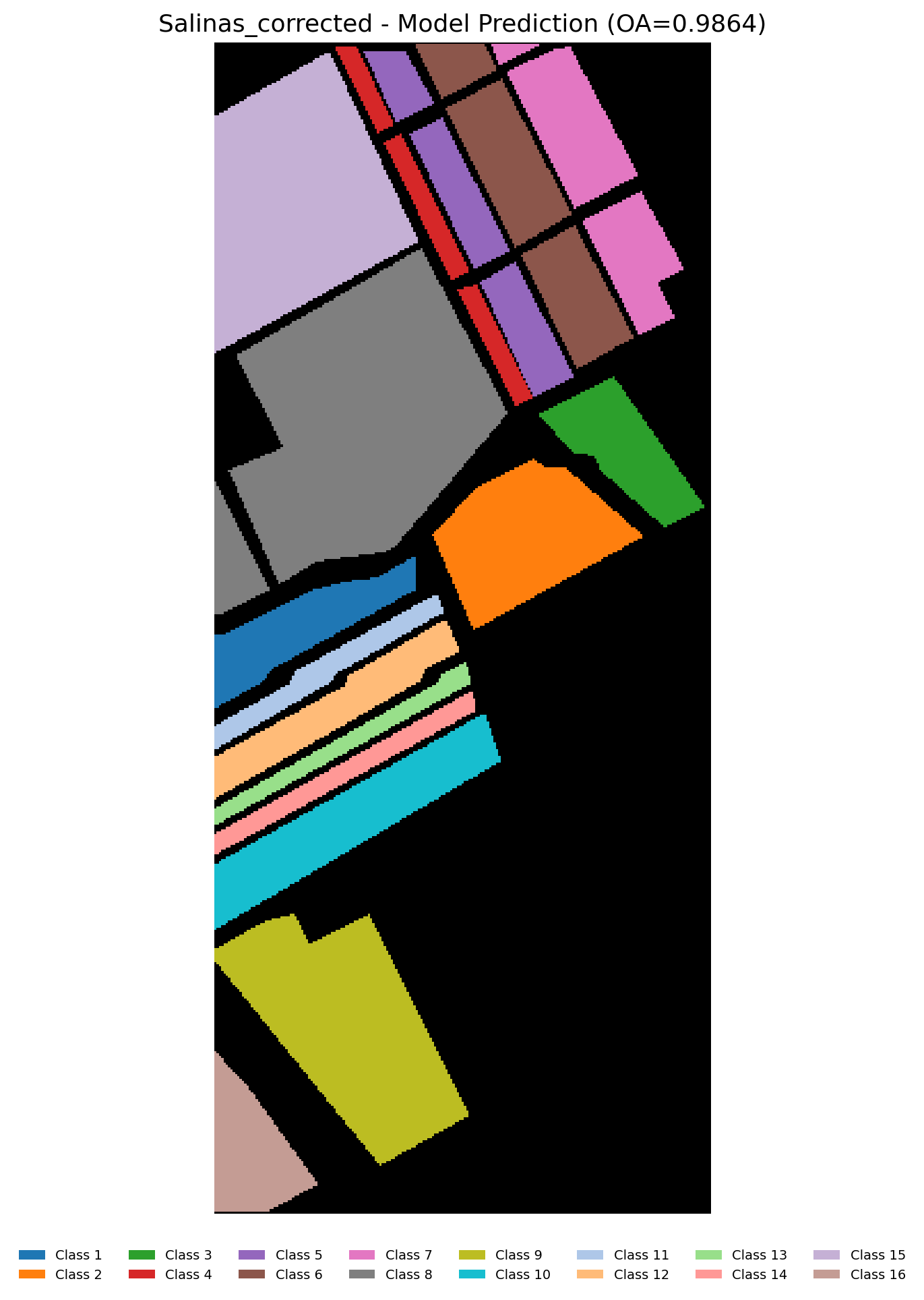}\\[-1pt]
        \small Prediction
    \end{minipage}
\end{tabular}

\caption{Salinas classification maps: ground truth (left) and SIGMA prediction (right).}
\label{fig:classmaps_salinas}
\end{figure*}

% \FloatBarrier
\subsection{Ablation Study}
\label{sec:ablation}
\begin{figure}[H]
\centering
\includegraphics[width=\columnwidth]{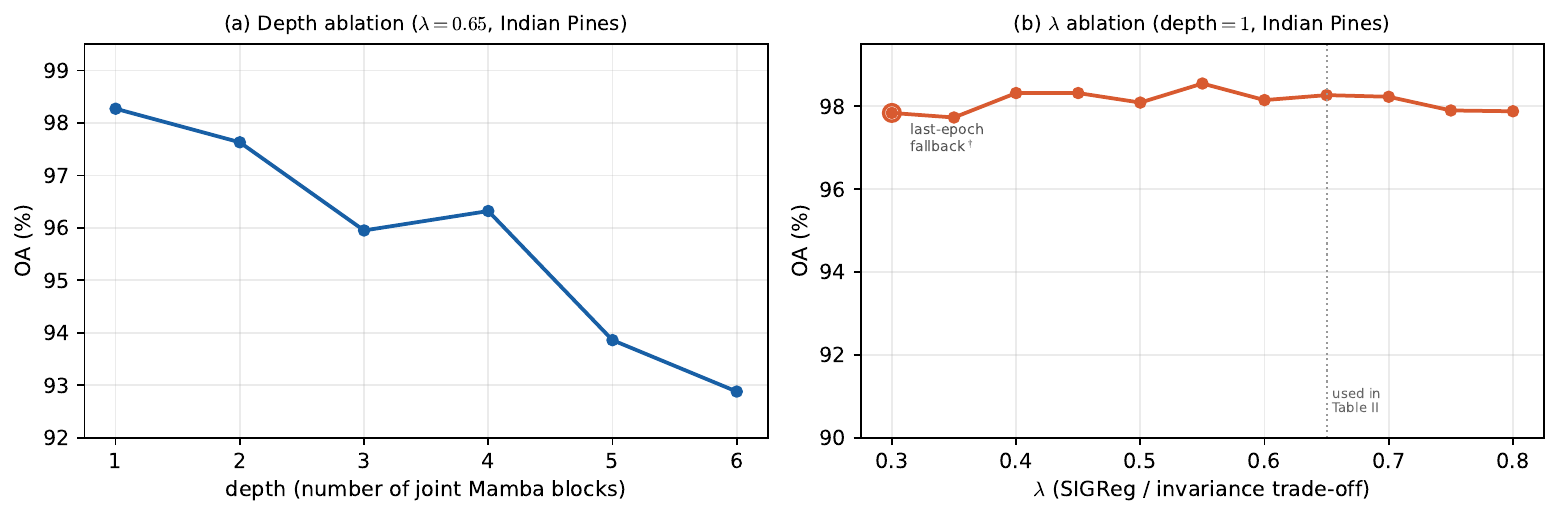}
\caption{Ablation of (a) the number of joint spectral-spatial blocks (depth) and (b) the SIGReg/invariance trade-off $\lambda$, both on Indian Pines, 800-epoch budget. $^\dagger$The $\lambda{=}0.30$ point had no saved best-validation checkpoint and reports its last-epoch (799) test OA instead.}
\label{fig:ablation}
\end{figure}

We ablate two hyperparameters unique to SIGMA's design on Indian Pines, using the sweep script summarized below (Figure~\ref{fig:ablation}, Tables~\ref{tab:ablation_depth}--\ref{tab:ablation_lamb}): encoder depth $\in\{1,2,3,4,5,6\}$ with $\lambda{=}0.65$ fixed, and $\lambda\in\{0.30,0.35,\dots,0.80\}$ with depth $=1$ fixed, all other hyperparameters held at Table~\ref{tab:main_results}'s IP values except for a smaller, 800-epoch budget (versus 1500 for the headline runs), since the ablation sweep needs to complete 16 full training runs. Depth $=1$ is unambiguously the best-performing setting we tested: OA falls from 98.27\% at depth $1$ to 92.88\% at depth $6$, declining roughly monotonically (with a small local reversal at depth $4$, OA 96.32\% versus depth $3$'s 95.95\%, that we attribute to run-to-run training noise rather than a systematic effect) as depth increases. This is consistent with the lightweight-network finding reported for the closely related S$^2$Mamba architecture, whose own layer-depth ablation likewise favors a single block \cite{wang2024s2mamba}, and is plausibly explained by the small amount of labeled supervision available to the online probe making a higher-capacity encoder easier to overfit against, even though the encoder itself never receives a classification gradient directly; the logged gate statistics offer corroborating evidence, with the outer gate's channel-averaged mean $\bar g$ rising from $0.52$ at depth $1$ to $0.55$ at depth $6$, indicating the spatial branch is leaned on increasingly heavily as depth grows, precisely the direction one would expect if the deeper spectral stream is starting to overfit its comparatively low-dimensional, sparsely-labeled input.

The $\lambda$ sweep (Table~\ref{tab:ablation_lamb}) shows a broad optimum: OA stays within $98.0$--$98.6\%$ for every $\lambda\in[0.40,0.70]$ and degrades gracefully toward either extreme (down to $97.7$--$97.9\%$ at $\lambda\in\{0.30,0.35,0.75,0.80\}$), so even $\lambda$ values that substantially de-emphasize SIGReg still avoid catastrophic collapse, consistent with SIGReg's role as a distributional regularizer rather than a hard constraint. The single best point in the sweep is $\lambda{=}0.55$ (OA $98.55\%$), narrowly ahead of $\lambda{=}0.65$ (OA $98.27\%$), the value we used for Indian Pines throughout Table~\ref{tab:main_results}; we did not retune Table~\ref{tab:main_results} against this sweep in order to keep the main comparison and this ablation independent, so Table~\ref{tab:main_results}'s reported $98.26\%$ should be read as a slight underestimate, by roughly a quarter of a point, of what SIGMA can reach on Indian Pines with $\lambda$ tuned directly against this sweep.

\begin{table}[!t]
\centering
\caption{Depth ablation (OA \%, $\lambda{=}0.65$, Indian Pines). Best in \textbf{bold}, second-best \underline{underlined}.}
\label{tab:ablation_depth}
\begin{tabular}{lcccccc}
\toprule
depth & 1 & 2 & 3 & 4 & 5 & 6 \\
\midrule
OA (\%) & \textbf{98.27} & \underline{97.63} & 95.95 & 96.32 & 93.86 & 92.88 \\
\bottomrule
\end{tabular}
\end{table}

\begin{table}[!t]
\centering
\caption{$\lambda$ ablation (OA \%, depth$=1$, Indian Pines). Best in \textbf{bold}, second-best \underline{underlined}.}
\label{tab:ablation_lamb}
\resizebox{\columnwidth}{!}{%
\begin{tabular}{lccccccccccc}
\toprule
$\lambda$ & 0.30 & 0.35 & 0.40 & 0.45 & 0.50 & 0.55 & 0.60 & 0.65 & 0.70 & 0.75 & 0.80 \\
\midrule
OA (\%) & 97.84$^\dagger$ & 97.73 & \underline{98.32} & 98.32 & 98.09 & \textbf{98.55} & 98.15 & 98.27 & 98.23 & 97.90 & 97.88 \\
\bottomrule
\end{tabular}}
\end{table}

\section{Conclusion}

We presented SIGMA, a self-supervised dual-branch spectral-spatial Mamba encoder for hyperspectral image classification that fuses spatial and spectral class-token representations with a learnable per-channel gate and is pretrained with the LeJEPA framework's SIGReg regularizer, which provably prevents representational collapse via random-projection isotropic-Gaussian matching rather than the teacher networks, stop-gradient asymmetries, or negative-pair mining that earlier self-supervised methods relied on. Under an identical evaluation protocol against five supervised baselines spanning SVM, CNN, transformer, and Mamba-based paradigms, SIGMA achieves the best overall accuracy on Indian Pines -- the smallest, most class-imbalanced, and lowest-ceiling of the three benchmarks we consider -- while remaining within roughly one point of the strongest supervised baseline on the near-saturated Salinas and Pavia University benchmarks. This pattern suggests that self-supervised pretraining's advantage in HSIC is concentrated precisely where labeled data is scarcest and classification is hardest, rather than uniformly across benchmarks already close to ceiling accuracy, and that adaptively gating spatial against spectral evidence -- a design choice this work shares with recent purely-supervised Mamba-based architectures -- remains valuable even when the encoder that produces those representations is never directly supervised. Future work includes evaluating SIGMA under lower label ratios, where we expect the gap between self-supervised and supervised pretraining to widen further, extending the dual-branch design to additional hyperspectral benchmarks and sensor modalities, and studying semi-supervised fine-tuning of the pretrained encoder rather than the frozen online-probe evaluation used here.

\bibliographystyle{IEEEtran}
\bibliography{references}

\end{document}